\documentclass[conference]{IEEEtran}
\IEEEoverridecommandlockouts
\usepackage{cite}
\usepackage{amsmath,amssymb,amsfonts}
\usepackage{graphicx}
\usepackage{textcomp}
\usepackage{xcolor}
\usepackage{booktabs}
\usepackage{array}
\usepackage{url}
\usepackage{tikz}
\usepackage[textsize=tiny]{todonotes}
\usepackage{subcaption}
\usepackage{eurosym}
\usepackage[xindy, toc, nogroupskip]
{glossaries}
\usetikzlibrary{shapes.geometric, arrows.meta, positioning, fit, backgrounds, calc}

\def\BibTeX{{\rm B\kern-.05em{\sc i\kern-.025em b}\kern-.08em
  T\kern-.1667em\lower.7ex\hbox{E}\kern-.125emX}}
  
\newacronym{ros2}{ROS\,2}{Robot Operating System 2}
\newacronym{vesc}{VESC}{Vedder Electronic Speed Controller}
\newacronym{imu}{IMU}{Inertial Measurement Unit}
\newacronym{can}{CAN}{Controller Area Network}
\newacronym{foc}{FOC}{Field-Oriented Control}
\newacronym{sbc}{SBC}{Single Board Computer}
\newacronym{rtos}{RTOS}{Real-Time Operating System}
\newacronym{rc}{RC}{Remote Control}
\newacronym{bldc}{BLDC}{Brushless DC}

\begin{document}

\title{RoboChief: A Highly Dynamic Holonomic Robot Platform for Logistics and Multi-Robot Research}

\author{
\IEEEauthorblockN{
\parbox{\textwidth}{
\centering
Dirk Höning\textsuperscript{1,*},
Aaron Xavier\textsuperscript{2,*},
Julia Freytag\textsuperscript{1},
Karol Piotr Rösner\textsuperscript{2},
Nils Gramse\textsuperscript{1},
Jan Knipschild\textsuperscript{1},
Benedikt Pschera\textsuperscript{1},
Rico Ahlbäumer\textsuperscript{1},
Frido Feldmeier\textsuperscript{1},
Jérôme Rutinowski\textsuperscript{2},
Marvin Wiedemann\textsuperscript{1},
Jan Emmerich\textsuperscript{1},\\
Moritz Roidl\textsuperscript{2},
Alice Kirchheim\textsuperscript{1,2}
}
}

\vspace{0.5em}

\IEEEauthorblockA{
\textsuperscript{1}\textit{Fraunhofer Institute for Material Flow and Logistics IML,
44227 Dortmund, Germany}
}

\IEEEauthorblockA{
\textsuperscript{2}\textit{Chair of Material Handling and Warehousing,
TU Dortmund University, 44227 Dortmund, Germany}
}

\IEEEauthorblockA{
Contact: firstname.lastname@tu-dortmund.de;
firstname.lastname@iml.fraunhofer.de
}
\thanks{\textsuperscript{*}Corresponding author}
}

\maketitle

\begin{abstract}
This paper presents RoboChief, a compact, affordable omnidirectional ground robot for agile indoor navigation. Existing research platforms that combine holonomic mobility with high speed are often expensive or rely on proprietary hardware. RoboChief instead pairs a three-wheel omnidirectional (Kiwi) drive with commodity components in a modular layout that allows additional sensors and compute to be integrated with little effort. In its default configuration, a Linux \gls{sbc} running \gls{ros2} directly commands three motor controllers operating brushless motors using \gls{foc}. As an independent case study, we further present a real-time variant that replaces the \gls{ros2} control path with dedicated real-time firmware on a heterogeneous system-on-chip. The platform is characterised through systematic experiments on trajectory tracking at various velocities, the payload--current--speed operating envelope, and runtime endurance. It reached $8.7\,\mathrm{m/s}$, and acceleration feedforward reduced the mean tracking error at $5\,\mathrm{m/s}$ from $30.4$ to $8.4\,\mathrm{cm}$. The control stack, the URDF robot descriptions, and a mock hardware interface for software-only experimentation are released as open source, with the hardware design to follow.
\end{abstract}


\glsresetall

\section{Introduction}

Omnidirectional mobile robots occupy an important niche in warehouse automation. Their ability to move in any direction without reorientation makes them particularly useful in cluttered indoor environments where conventional differential-drive platforms must execute multi-step manoeuvres. However, combining high-speed omnidirectional mobility with affordability, modularity, and an accessible control architecture remains a challenge.

 \begin{figure}[h]
   \centering
   \includegraphics[width=\linewidth]{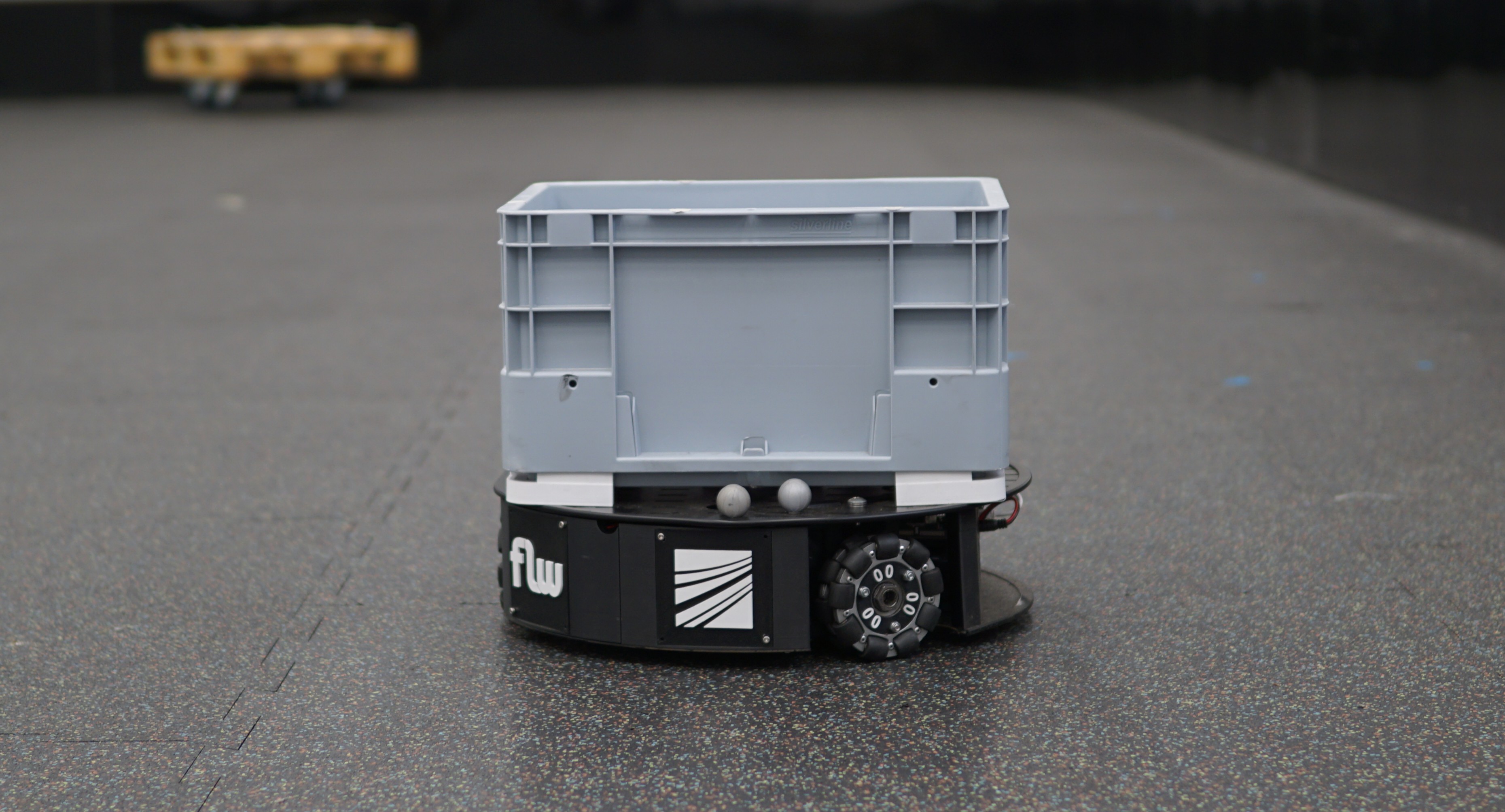}
   \caption{RoboChief carrying a standard small load carrier.}
   \label{fig:rc}
 \end{figure}

Several research and industrial platforms address different aspects of this challenge. The KUKA youBot~\cite{YouBot2011} established the omnidirectional mobile base as a commercial reference platform for research, but has since been discontinued. With a speed of up to $0.8\,\mathrm{m/s}$ and a reported price of approximately \$30,000~\cite{RoboMaster2024}, it is neither agile nor affordable. Open-source alternatives such as Robotont~\cite{Robotont2024}, three-wheel omnidirectional \gls{ros2}-supported platform, ROMR~\cite{ROMR2023}, the mecanum-drive MoMo~\cite{momo2024}, and the widely adopted TurtleBot family~\cite{TurtleBot2020,turtlebot4manual}, prioritise accessibility but offer comparatively limited driving speeds. F1TENTH~\cite{F1TENTH2020} and MuSHR~\cite{MuSHR2019} are fast but non-holonomic; the Robotarium~\cite{Robotarium2017} and Duckietown~\cite{Duckietown2017} multi-robot testbeds use small, slow robots. 

A survey of seventeen omnidirectional platforms~\cite{RoboMaster2024} reports no commercial system exceeding $2.7\,\mathrm{m/s}$, with reported costs of up to \$50,000. The Cambridge RoboMaster~\cite{RoboMaster2024}, demonstrates agile trajectory tracking at up to $4.45\,\mathrm{m/s}$ on a \$1,000 \gls{ros2} platform. However, it relies on a proprietary consumer platform with a reverse-engineered motor interface. At the high end of the design space, LoadRunner~\cite{loadrunner2020}, a high-speed warehousing robot, combines an omnidirectional chassis with speeds of up to $10\,\mathrm{m/s}$ and a payload of roughly $30\,\mathrm{kg}$ per vehicle. It is industrially licensed and neither open source nor commercially available. 

RoboChief (Fig.~\ref{fig:rc}) aims to bridge the gap between accessible research platforms and high-speed industrial systems. The platform combines a three-wheel omnidirectional (Kiwi) drive with commodity brushless motors and \gls{foc}-based motor control. Modularity is a central design principle of RoboChief, allowing the platform to be adapted to different research requirements through the integration of additional sensors, computing hardware, and alternative control architectures without requiring a fundamental redesign of the platform. With a measured unloaded peak speed of $8.7\,\mathrm{m/s}$, a payload capacity of $25\,\mathrm{kg}$, a platform mass of $11.7\,\mathrm{kg}$, and component costs of approximately \euro{}1,500--\euro{}2,000, RoboChief provides an affordable platform for research into agile indoor navigation and multi-robot coordination.

The primary contributions of this work are:
\begin{itemize}
\item A compact, affordable, and modular three-wheel omnidirectional robot platform designed for high-speed indoor operation, including a description of its mechanical, electrical, and computational architecture.
\item An open-source \gls{ros2} drive stack comprising the \texttt{ros2\_control} hardware interface and controller, URDF robot descriptions, and a mock hardware interface that enables software-only experimentation.
\item An independent case study of MP1, a real-time control variant based on dedicated firmware running on a heterogeneous system-on-chip.
\item A systematic experimental characterisation covering trajectory tracking at various velocities for both variants, the payload--current--speed operating envelope, and overall runtime endurance.
\end{itemize}

The full documentation and source code for RoboChief are available at \url{https://robochief.github.io}.

\section{Platform Design}
\label{sec:hw}
RoboChief is built around a compact, self-contained chassis using commodity components. Its modular architecture comprises four core subsystems: a three-wheel omnidirectional (Kiwi) drive, three \gls{bldc} motors with dedicated \gls{vesc}-compatible motor controllers, an onboard compute unit, and a battery-powered electrical system.

\subsection{Mechanical Configuration}

The mechanical structure of RoboChief consists of two circular plates with a diameter of $440\,\mathrm{mm}$ and a thickness of approximately $2\,\mathrm{mm}$ each. The lower plate is made of steel to provide structural stability, while the removable upper plate is made of aluminium to reduce weight and facilitate access to the internal components.

\begin{figure}[ht!]
    \centering
    \includegraphics[width=0.8\columnwidth]{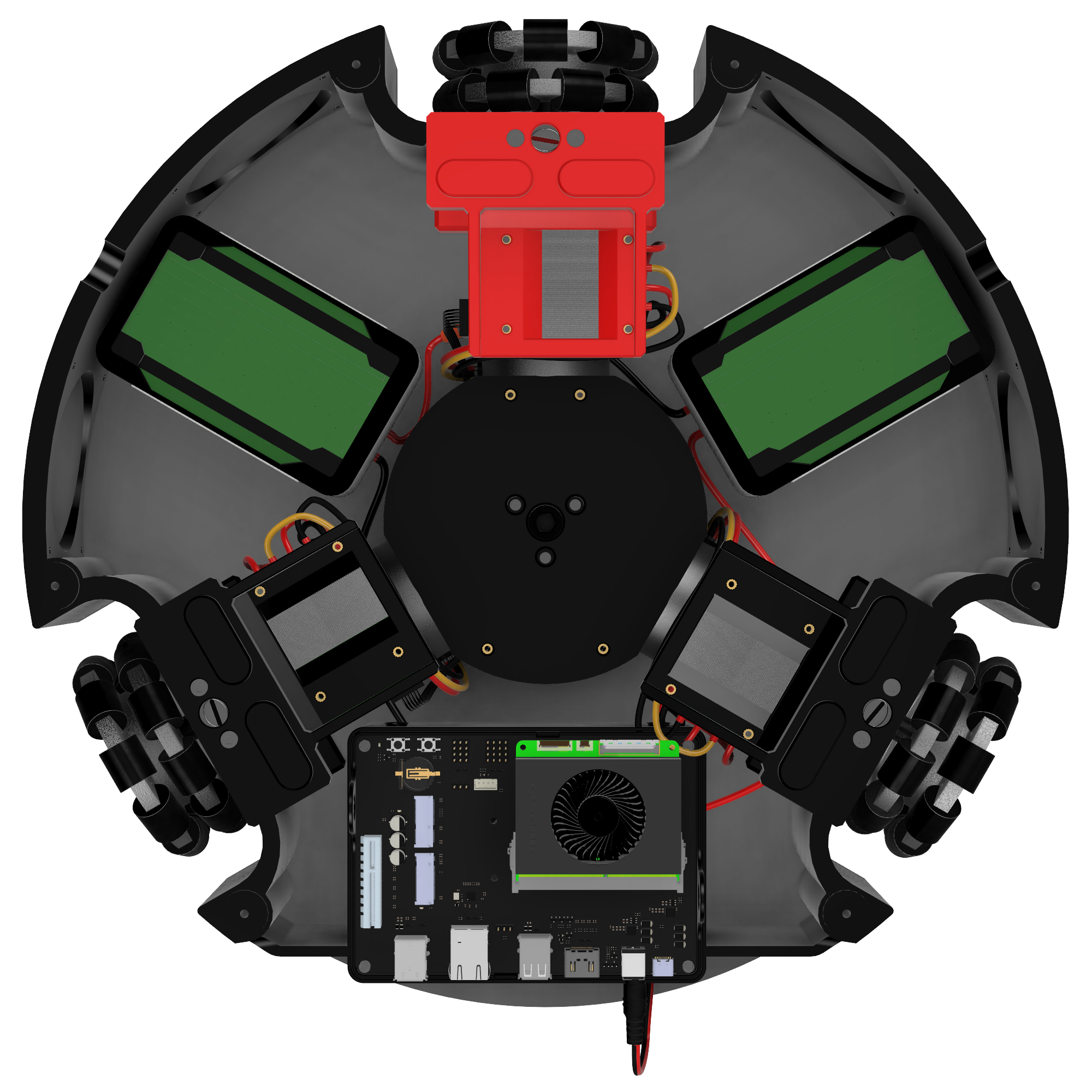}
    \caption{Rendering of RoboChief's internal component layout. 
    }
    \label{fig:rc-cad}
\end{figure}

The upper plate features a mounting hole pattern that allows additional sensors, computing hardware, and other application-specific components to be integrated without modifying the underlying chassis.
The Kiwi (or Killough) arrangement \cite{313098} avoids the kinematic redundancy that complicates four-wheel designs \cite{CampionBd96}. This configuration enables simultaneous planar translation and rotation about the vertical axis (see Fig.~\ref{fig:rc-cad}).

\subsection{Actuators and Motor Controllers}
In our setup, each $100\,\mathrm{mm}$ omniwheel is driven by a \gls{bldc} motor with an integrated 4.3:1 planetary gearbox, rated at $115\,\mathrm{W}$ at $24\,\mathrm{V}$ DC. Other motor configurations are possible as well.
Each motor is controlled by a dedicated \gls{vesc}-compatible electronic speed controller implementing \gls{foc}. The three controllers communicate with the onboard computer over a \gls{can} bus, which carries the wheel velocity setpoints and returns the motor feedback (electrical RPM, motor current, input voltage, and tachometer count) used for odometry and telemetry.

\subsection{Onboard Compute}
RoboChief supports two onboard computing configurations. In its default configuration, a single Linux \gls{sbc}
runs the \gls{ros2} stack and the \texttt{ros2\_control} loop. No dedicated real-time microcontroller is required, as the \gls{vesc} controllers handle the time-critical motor control loops locally. The software stack has been validated on both x86-64 and AArch64 architectures, allowing different computing platforms to be integrated without relying on a specific vendor or board.
A second, real-time configuration (MP1) is presented in Section~\ref{sec:mp1}.

\subsection{Power System}

The robot is powered by two commercial $18\,\mathrm{V}$ lithium-ion battery packs wired in series to form a $36\,\mathrm{V}$ (10S, $41\,\mathrm{V}$ fully charged) DC bus that feeds the \gls{vesc} stages directly. Onboard DC-DC regulators derive $12\,\mathrm{V}$ rails for the \gls{sbc} and peripheral power. The pack voltage and the summed motor current are derived from the \gls{vesc} feedback and published to \gls{ros2} for monitoring. 

\section{Open Architecture}
\label{sec:sw}
The default control configuration of RoboChief is built upon \gls{ros2}~\cite{doi:10.1126/scirobotics.abm6074} and the \texttt{ros2\_control} framework. Standardised interfaces decouple hardware-dependent functions from higher-level robotics applications, allowing individual components to be replaced or extended independently.

\subsection{Hardware Interface and Controller}

The drive stack follows the layered \texttt{ros2\_control} architecture. A hardware interface manages communication with the motor controllers over the \gls{can} bus and exposes wheel velocity commands and motor feedback to the drive controller.

The drive controller converts commanded body-frame velocities into individual wheel velocities using the inverse kinematics of the three-wheel configuration, while measured wheel velocities are integrated to provide wheel-odometry estimates. Velocity commands are subject to configurable limits and a command-timeout mechanism that brings the wheel velocities to zero when communication is interrupted, with the control loop operating at $200\,\mathrm{Hz}$. 

\subsection{Localisation and Extensibility}

The control architecture is intentionally independent of any specific localisation technology. Wheel odometry is provided through standard \gls{ros2} interfaces, allowing external localisation and sensor fusion methods to be integrated without modifying the hardware interface or drive controller.
The platform has been used with onboard 3D LiDAR-based localisation and an external Vicon motion capture system for ground-truth measurements.

\subsection{Open-source Release and Interoperability}
RoboChief follows a staged open-source release strategy. The initial release includes the \texttt{ros2\_control} hardware interface and omni-drive controller, the URDF robot descriptions, and a mock hardware interface. The mock hardware interface substitutes the physical motor controllers, enabling the drive stack to operate without access to the physical robot.
The mechanical design and electronics documentation will be released following completion of the institutional release process. 
In addition, compatibility with the VDA 5050 communication standard~\cite{vda5050} is currently under development to extend interoperability with industrial fleet management systems.

\begin{figure*}[t]
\centering
\includegraphics[width=\textwidth]{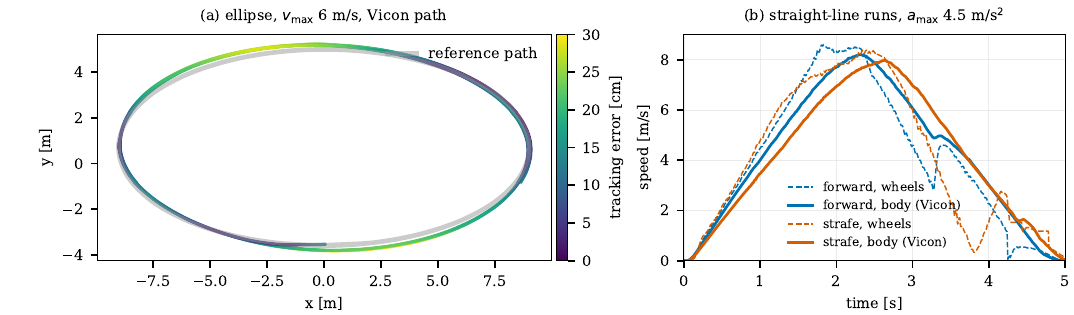}
\caption{(a) Ground Truth path on the elliptical loop at $v_{\max} = 6\,\mathrm{m/s}$, coloured by tracking error. (b) Straight-line runs at $a_{\max} = 4.5\,\mathrm{m/s^2}$: driving forwards the body reaches $8.2\,\mathrm{m/s}$ but overruns the planned stop; in strafe the wheels slip by up to $38\,\%$ during acceleration.}
\label{fig:tracking}
\end{figure*}

\section{Case Study: Real-Time Variant}
\label{sec:mp1}
To demonstrate the flexibility of RoboChief's modular architecture, an alternative control configuration, referred to as MP1, was implemented using an STM32MP1\footnote{\url{https://www.st.com/en/microcontrollers-microprocessors/stm32mp1-series.html}} heterogeneous system-on-chip combining a Cortex-M4 real-time core with a Cortex-A7 application processor running Linux. This configuration replaces the default \gls{sbc} and the \texttt{ros2\_control} drive path while retaining the mechanical chassis, the \gls{vesc} motor controllers, and the power system.

The Cortex-M4 executes the controller at $500\,\mathrm{Hz}$ on bare-metal firmware with a lightweight cooperative task scheduler instead of a full \gls{rtos}. Control and \gls{imu} tasks are executed at intervals of $2\,\mathrm{ms}$, while \gls{can} and communication tasks operate at intervals of $1\,\mathrm{ms}$. The resulting latency from sensor acquisition to the transmission of a motor command is below $3\,\mathrm{ms}$. The control logic is designed in MATLAB/Simulink, with C code generated using Embedded Coder. The firmware communicates directly with the three \glspl{vesc} motor controllers over the \gls{can} bus, acquires measurements from a six-axis \gls{imu} via SPI, and supports manual control through a radio receiver. The direct integration of the radio receiver into the embedded control architecture provides an additional safety measure by enabling manual operator intervention independently of the Linux-based control stack. Telemetry and velocity commands are exchanged with the Linux system over a communication bridge based on Protocol Buffers and ZeroMQ. A dedicated \gls{ros2} driver node provides the interface to higher-level robotics applications. This architecture separates time-critical control tasks from the non-deterministic Linux execution environment while maintaining compatibility with the \gls{ros2} ecosystem.

\section{Experimental Evaluation}
\label{sec:exp}
We characterise (i) trajectory tracking at various velocities, (ii) the payload--current--speed operating envelope, and (iii) runtime endurance. Unless stated otherwise, experiments use the \texttt{ros2\_control} configuration in an indoor hall of about $20 \times 10.6\,\mathrm{m}$. Ground truth is provided by a Vicon motion-capture system at $200\,\mathrm{Hz}$, with the robot clock synchronised to Vicon. A centripetal Catmull--Rom spline through the waypoints defines the path, and a forward--backward pass assigns a speed profile bounded by the maximum speed $v_{\max}$, a friction circle of radius $a_{\max}$ that includes the centripetal acceleration, yaw-rate limits, and the maximum wheel speed. A follower tracks the timed reference as
\begin{equation}
\mathbf{u} = s\,\mathbf{v}_{\mathrm{ref}} + \tau\,\mathbf{a}_{\mathrm{ref}} + k_p\,\mathbf{e},
\label{eq:follower}
\end{equation}
where $\mathbf{v}_{\mathrm{ref}}$ and $\mathbf{a}_{\mathrm{ref}}$ are the reference velocity and acceleration, $\mathbf{e}$ is the position error, and $k_p = 1.5\,\mathrm{s^{-1}}$. The tracking error is the distance to the time-indexed reference.

\subsection{Trajectory tracking at various velocities}
Tracking was evaluated over a matrix of driving modes with $a_{\max} = 3.5\,\mathrm{m/s^2}$, $\tau = 0.25\,\mathrm{s}$, and $s = 1$: $18\,\mathrm{m}$ straights driven forwards and sideways (strafe), and five laps of a $43\,\mathrm{m}$ elliptical loop with the heading tangent to the path, or held fixed so that the body translates along all axes (Tab.~\ref{tab:tracking}). The mean error grows from $3$--$4\,\mathrm{cm}$ at $2\,\mathrm{m/s}$ to $11$--$14\,\mathrm{cm}$ at $6\,\mathrm{m/s}$, as the robot increasingly falls behind the reference and runs wide in the turns; with fixed heading it doubles. On a stadium loop at $5\,\mathrm{m/s}$, acceleration feedforward reduced the mean error from $30.4\,\mathrm{cm}$ ($\tau = 0$) to $8.4\,\mathrm{cm}$. Fig.~\ref{fig:tracking}a shows the ellipse at $6\,\mathrm{m/s}$; the error peaks where the robot brakes into the tight ends.

\begin{table}[t]
\caption{Mean tracking error [cm], \gls{ros2}\,/\,MP1, vs.\ $v_{\max}$ [m/s] ($a_{\max} = 3.5\,\mathrm{m/s^2}$, same plans, Vicon ground truth).}
\label{tab:tracking}
\centering
\setlength{\tabcolsep}{4pt}
\begin{tabular}{lrrrr}
\toprule
\textbf{Path, mode} & \textbf{2} & \textbf{4} & \textbf{6} & \textbf{6.9--7.8$^a$} \\
\midrule
Straight, forward  & 3.7\,/\,2.8 & 7.4\,/\,6.9  & 11.3\,/\,16.2 & 15.7$^b$\,/\,23.9 \\
Straight, strafe   & 3.8\,/\,2.1 & 7.3\,/\,6.4  & 13.2\,/\,25.2 & 16.9\,/\,37.4 \\
Ellipse            & 3.8\,/\,3.1 & 5.3\,/\,19.8 & 14.2\,/\,40.5 & 18.5\,/\,38.0 \\
Ellipse, heading held & 3.0\,/\,4.4$^c$ & 11.7\,/\,19.3 & 25.2\,/\,38.9 & 27.4\,/\,46.1$^b$ \\
\bottomrule
\multicolumn{5}{p{0.95\columnwidth}}{\footnotesize $^a$ Straights $7.3$--$7.8$ (peak $7.4\,\mathrm{m/s}$), ellipses $6.9$; first lap entry excluded. $^b$ Stopped early by the tracking gate. $^c$ MP1 with $\tau = 0.22\,\mathrm{s}$.}
\end{tabular}
\end{table}

Straight-line runs establish the speed limits (Fig.~\ref{fig:tracking}b). Up to about $6.5\,\mathrm{m/s}$ acceleration is limited by traction; above it, the available acceleration decreases approximately linearly, extrapolating to zero at about $9.5\,\mathrm{m/s}$, and braking at speed reaches $3.2$--$3.5\,\mathrm{m/s^2}$. At $a_{\max} = 3.5\,\mathrm{m/s^2}$ the body peaked at $7.4\,\mathrm{m/s}$ within the $18\,\mathrm{m}$ straight, with the wheels running $7$--$15\,\%$ faster than the body during acceleration. Raising $a_{\max}$ to $4.5\,\mathrm{m/s^2}$, the robot reached $8.2\,\mathrm{m/s}$ driving forwards with similar slip ($10$--$16\,\%$), but it could not brake in time: the tracking gate ($0.5\,\mathrm{m}$) stopped the run, which ran out $3\,\mathrm{m}$ beyond the planned stop. Driving sideways, the slip rose to $28$--$38\,\%$. At $a_{\max} = 5.5\,\mathrm{m/s^2}$, four forward runs peaked at $8.4$--$8.7\,\mathrm{m/s}$ ($18$--$29\,\%$ slip) but entered the run-out zone at $3.5$--$5\,\mathrm{m/s}$. Forwards, speeds above $8\,\mathrm{m/s}$ are thus limited by the stopping distance available in the arena, while in strafe traction limits the usable acceleration.
MP1 was driven along the same plans, with the follower replaced by the closed loop in its firmware ($\tau = 0.12\,\mathrm{s}$). Up to $4\,\mathrm{m/s}$ on the straights and $2\,\mathrm{m/s}$ on the ellipse it tracks as well as or better than the \texttt{ros2\_control} configuration (Tab.~\ref{tab:tracking}). At higher speeds its error grows faster, mostly as along-track lag, while its onboard velocity estimate overstates the body speed by up to $13\,\%$ at $7.4\,\mathrm{m/s}$. Raising $\tau$ to $0.22\,\mathrm{s}$ reduced the error on the ellipse at $6.9\,\mathrm{m/s}$ from $38.0$ to $27.1\,\mathrm{cm}$, and with heading held from $46.1$ to $30.0\,\mathrm{cm}$, indicating that the MP1 controller has not yet been tuned to its limit.

\subsection{Payload--current--speed operating envelope}
Payloads of up to $25\,\mathrm{kg}$ were transported; the campaign was limited to this value for braking safety, while the motor datasheet allows up to $50\,\mathrm{kg}$ at reduced speed and acceleration. The pack current (sum of the \gls{vesc} input currents) and the motor currents were logged on a $17\,\mathrm{m}$ oval at $v_{\max} = 2\,\mathrm{m/s}$. Driven continuously, the $25\,\mathrm{kg}$ load raised the consumption from $1.9$ to $8.9\,\mathrm{Wh/km}$, mostly through rolling losses. With a stop after every lap it rose to $15.7\,\mathrm{Wh/km}$ ($68\,\mathrm{W}$ mean) at $a_{\max} = 2.5\,\mathrm{m/s^2}$ and $20.7\,\mathrm{Wh/km}$ ($102\,\mathrm{W}$) at $3.5\,\mathrm{m/s^2}$. The pack current peaked at $13.2\,\mathrm{A}$, two thirds of the $20\,\mathrm{A}$ fuse rating, and single motor currents at $29\,\mathrm{A}$. Across the loaded runs the robot achieved only $1.9$--$2.8\,\mathrm{m/s^2}$ of the planned $2.5$--$4.5\,\mathrm{m/s^2}$ and the mean tracking error rose to $15$--$28\,\mathrm{cm}$; as wheel odometry and Vicon agreed during launches, this points to the motor controllers' speed loops rather than wheel slip.

\subsection{Runtime endurance}
Endurance was assessed over a $155\,\mathrm{min}$ test session that included $22.7\,\mathrm{min}$ of driving ($15\,\%$ duty cycle), mostly loops at $5$--$6.5\,\mathrm{m/s}$ and straight-line runs. The resting pack voltage fell from $38.6$ to $35.0\,\mathrm{V}$, i.e.\ by about $0.14\,\mathrm{V}$ per minute of driving, with no measurable drain while idle between runs. Extrapolating from full charge ($41\,\mathrm{V}$, $4.1\,\mathrm{V}$ per cell) to $33\,\mathrm{V}$ ($3.3\,\mathrm{V}$ per cell) yields an estimated $50$--$75\,\mathrm{min}$ of such aggressive driving per charge, or roughly $5$--$8\,\mathrm{h}$ of experimentation at the observed duty cycle. With the nominal $216\,\mathrm{Wh}$ pack, the loaded stop-and-go consumption above corresponds to about $2$--$3\,\mathrm{h}$ of driving with $25\,\mathrm{kg}$. Below a resting voltage of about $35\,\mathrm{V}$, fast runs risk sagging into the undervoltage cutoff of the motor controllers.

\section{Conclusion}
\label{sec:conc}

In this work, we presented RoboChief, an affordable and modular omnidirectional robot platform for agile indoor navigation. The MP1 case study shows that the same chassis also supports a real-time control architecture, which matches the tracking accuracy of the \texttt{ros2\_control} configuration up to $4\,\mathrm{m/s}$ on the straights. Experiments with motion-capture ground truth demonstrated a peak body speed of $8.7\,\mathrm{m/s}$ and closed-loop trajectory tracking with a mean error of $11$--$14\,\mathrm{cm}$ at $6\,\mathrm{m/s}$ with acceleration feedforward. The platform transported payloads of at least $25\,\mathrm{kg}$ and provides an estimated $50$--$75\,\mathrm{min}$ of aggressive driving per charge.

Future work addresses traction-aware planning and multi-robot operation. The \texttt{ros2\_control} drive stack, URDF descriptions, and mock hardware interface are available now, and the hardware design will follow.



\clearpage
\bibliography{literature}
\bibliographystyle{IEEEtran}
\clearpage
\twocolumn[{%
\section*{Supplementary Material}
\centering
\refstepcounter{table}\label{tab:supp}
{\footnotesize \MakeUppercase{\tablename}~\thetable: Description of supplementary materials and how they reproduce the results.\par}\vspace{4pt}
\begin{tabular}{p{0.04\textwidth}>{\raggedright\arraybackslash}p{0.2\textwidth}>{\raggedright\arraybackslash}p{0.15\textwidth}>{\raggedright\arraybackslash}p{0.5\textwidth}}
\toprule
\textbf{ID} & \textbf{Item} & \textbf{Type/location} & \textbf{Description and use} \\
\midrule
S1 & \texttt{ros2\_control} drive stack & Repository (anon.\ link TBD) & Hardware interface for the \glspl{vesc} over SocketCAN, omni-drive controller (inverse/forward Kiwi kinematics, odometry, command timeout), battery and \gls{imu} broadcasters, and launch files. Builds on \gls{ros2} Humble. \\
S2 & Robot description and mock interface & Repository (part of S1) & URDF/xacro description of the platform and the \texttt{use\_mock\_hardware} option, which replaces the motor controllers by \texttt{mock\_components/GenericSystem} so that the full stack can be run without the robot. \\
S3 & Trajectory planner and follower & Repository (part of S1) & Path-first planner (Catmull--Rom path, friction-circle speed profile) and waypoint follower implementing Eq.~\eqref{eq:follower}; waypoint files for the straights and ellipses of Table~\ref{tab:tracking}. \\
S4 & Experiment dataset & Dataset (anon.\ link TBD) & \gls{ros2} bags of the tracking matrix and top-speed runs: Vicon pose ($200\,\mathrm{Hz}$), wheel odometry, \gls{imu}, motor current and pack voltage, follower reference and tracking error. \\
S5 & Analysis scripts & Repository (anon.\ link TBD) & Python scripts that index the runs and regenerate Table~\ref{tab:tracking}, Fig.~\ref{fig:tracking}, the slip figures, and the voltage-sag and endurance estimates from S4. \\
S6 & Video & Attached file (TBD) & High-speed straight-line and elliptical runs, including the strafe runs at $a_{\max} = 4.5\,\mathrm{m/s^2}$. \\
S7 & MP1 firmware & TBD (release status) & Cortex-M4 firmware and \gls{ros2} bridge of Section~\ref{sec:mp1}. \\
\bottomrule
\end{tabular}
}]

\end{document}